\documentclass[conference]{IEEEtran}
\usepackage{times}
\usepackage{graphicx}
\usepackage{amsmath,amssymb}

\usepackage[numbers]{natbib}
\usepackage{multicol}
\usepackage{booktabs}
\usepackage[bookmarks=true]{hyperref}

\usepackage{xcolor}

\hypersetup{pdftitle={MotionAlign: Motion-Guided Spatial Alignment for Human-Robot Calibration}, pdfauthor={}, pdfsubject={}, pdfkeywords={}}

\usepackage{caption}
\renewcommand{\thetable}{\arabic{table}}

\begin{document}

\title{MotionAlign: Motion-Guided Spatial Alignment \\ for Human--Robot Calibration}

% You will get a Paper-ID when submitting a pdf file to the conference system
%\author{Author Names Omitted for Anonymous Review. Paper-ID [add your ID here]}

%\author{\authorblockN{Michael Shell}
%\authorblockA{School of Electrical and\\Computer Engineering\\
%Georgia Institute of Technology\\
%Atlanta, Georgia 30332--0250\\
%Email: mshell@ece.gatech.edu}
%\and
%\authorblockA{Twentieth Century Fox\\
%\and
%\authorblockN{James Kirk\\ and Montgomery Scott}
%\authorblockA{Starfleet Academy\\
%San Francisco, California 96678-2391\\

% avoiding spaces at the end of the author lines is not a problem with
% conference papers because we don't use \thanks or \IEEEmembership

\author{\authorblockN{Tianyi Wang\authorrefmark{1}\authorrefmark{3},
Khoa Nguyen\authorrefmark{2}\authorrefmark{3},
Ashwin Bardhwaj\authorrefmark{2}\authorrefmark{3},
Zihan Zhou\authorrefmark{2},
Jiseop Byeon\authorrefmark{1}, \\
Christian Claudel\authorrefmark{1}\authorrefmark{4}, and
Alexandre Bayen\authorrefmark{2}}
\authorblockA{\authorrefmark{1}Department of Civil, Architectural, and Environmental Engineering\\
The University of Texas at Austin, Austin, TX 78712, USA}
\authorblockA{\authorrefmark{2}Department of Electrical Engineering and Computer Sciences\\
University of California, Berkeley, CA 94720, USA}
\authorblockA{\authorrefmark{3}These authors contributed equally to this work.}
\authorblockA{\authorrefmark{4}Corresponding Author. Email: christian.claudel@utexas.edu.}}

\maketitle

\begin{abstract}
Accurate spatial alignment between heterogeneous agents is essential for human--robot collaboration but remains challenging due to asymmetric sensing perspectives, geometric degeneracy, association ambiguity, and independently accumulated localization drift.
To address these problems, this paper proposes MotionAlign, a motion-guided spatial alignment framework for automatic human--robot calibration using onboard \mbox{RGB-D} observations and odometry from both headsets and robots, without fiducial markers or prior alignment.
Without any robot detector or appearance model, MotionAlign identifies the robot among anonymous moving objects by matching their observed motion to its communicated odometry, jointly estimating this association and the inter-frame transformation.
An analytical observability characterization establishes the relationship between trajectory dispersion, yaw uncertainty, and rotational ambiguity, enabling fusion of odometry- and geometry-based constraints.
A multi-hypothesis estimator integrates motion, geometric, and visibility evidence to resolve competing alignments and realize confidence-aware commitment and recovery.
On a real walk, MotionAlign achieves median and 90th-percentile overlay errors of 0.10\,m and 0.20\,m, respectively, reducing the median by 75\% and the 90th percentile by 89\% relative to a one-time AprilTag alignment followed by odometry.
In replay-based tests involving synthetic competing movers, MotionAlign eliminates incorrect initial commitments when the robot remains visible and recovers from incorrect commitments under intermittent visibility.
\end{abstract}

\IEEEpeerreviewmaketitle

\section{Introduction}
\label{sec:introduction}

\begin{figure*}[t!]
  \centering
  \includegraphics[width=\textwidth]{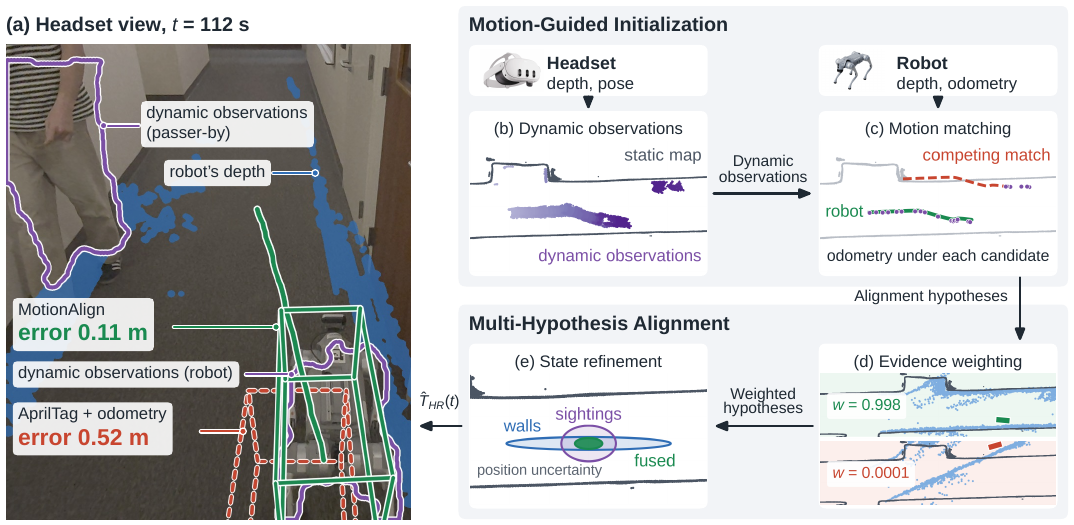}
  \caption{Overview of the proposed \textbf{MotionAlign} framework. (a) Headset view in a real-walk scenario, with spatial alignment estimated by \textbf{MotionAlign} (green) and by AprilTag + odometry (dashed red). (b--c) Anonymous dynamic observations are associated with the robot's communicated odometry to generate candidate inter-frame transformations, potentially involving multiple moving agents. (d--e) Competing hypotheses are evaluated using static geometric consistency and dynamic motion evidence, while complementary measurement information is integrated to refine the inter-frame transformation $\hat{T}_{\mathcal{H}\mathcal{R}}(t)$.}
\label{fig:arch}
\end{figure*}

Recent advances in wearable augmented reality (AR) technology have led to growing interest in bi-directional communication interfaces for human--robot collaboration (HRC) \cite{wang2026xr}.
However, AR headsets and robots typically maintain independent coordinate frames through their respective simultaneous localization and mapping (SLAM) systems.
Therefore, accurate spatial alignment between different parties is fundamental to visualizing robot perceptions, interpreting planned trajectories, and communicating spatial instructions within a consistent physical environment \cite{chen20243d}. 
Many existing studies have demonstrated the benefits of co-localization for human spatial awareness during HRC, but many calibration approaches still rely on fiducial markers~\cite{olson2011apriltag}, external tracking~\cite{erat2018drone}, or additional sensing instrumentation~\cite{nguyen2023relative}.
With a system that relies only on native sensors, deployment overhead can be reduced, allowing for more operational flexibility. 
Furthermore, independently accumulated localization drift can progressively degrade spatial consistency even after successful initialization.
These challenges motivate an automatic calibration framework capable of establishing and continuously maintaining inter-frame alignment using only onboard sensing and localization.

Spatial alignment between independently constructed maps commonly relies on shared environmental geometry.
Conventional registration pipelines establish geometric correspondences using local descriptors, such as fast point feature histogram (FPFH)~\cite{rusu2009fast}, estimate initial transformations through random sample consensus (RANSAC)~\cite{fischler1981random}, and subsequently refine them via iterative closest point (ICP)~\cite{besl1992amethod}.
To improve registration robustness, Go-ICP~\cite{yang2015go} and TEASER~\cite{yang2020teaser} employ globally optimal and certifiable estimation strategies, respectively.
Some other methods further employ graph-based consistency~\cite{wu2026mhopreg}, learned correspondences~\cite{seo2025buffer}, and degeneracy-aware optimization~\cite{tuna2025informed}.
Object-based approaches, including semantic collaborative SLAM~\cite{fernandez2024multi,liu2025slideslam}, scene graph registration~\cite{chen2026opensga,liu2025sg}, and ROMAN~\cite{peterson2024roman}, leverage higher-level environmental representations to improve correspondence robustness under viewpoint variations.
Despite these advances, both geometry- and object-based registration remain constrained by the availability and distinctiveness of shared environmental observations.
Structurally degenerate environments may provide insufficient constraints along particular transformation directions, while repetitive or symmetric environments may admit multiple physically distinct but geometrically consistent alignments.
These limitations are further enlarged by discrepancies in sensor mounting heights and viewing perspectives between AR headsets and robots, resulting in asymmetric environmental observations and limited map overlap.

Beyond static environmental correspondences, temporal consistency and odometry provide additional constraints for addressing spatial ambiguity and mitigating localization drift. 
Temporal multi-hypothesis alignment methods, such as TCAFF \cite{peterson2025tcaff}, evaluate multiple candidate transformations derived from object-map associations and utilize their temporal consistency to initialize and continuously refine inter-agent alignment.
However, finite-window hypothesis evaluation may eliminate plausible transformations before sufficient evidence is available, while incorrect transformations may remain temporally consistent in persistently ambiguous environments.
Nguyen et al.~\cite{nguyen2020vision} and Zhou et al.~\cite{zhou2021ego} combine direct observations of robots with their odometry to establish spatial constraints, independent of shared environmental features.
However, some approaches~\cite{fishberg2024murp,nguyen2020vision,xu2022omni} rely on robot-specific trained detectors or supplementary sensing modalities, limiting their generalization across different robot embodiments and sensor configurations.
Furthermore, position-based motion correspondence may provide insufficient constraints under limited motion excitation, while occlusion and limited sensing coverage restrict the availability of direct inter-agent observations.

To address these challenges, we propose \textbf{MotionAlign} (Fig.~\ref{fig:arch}), a motion-guided spatial alignment framework for automatic human--robot calibration using only onboard \mbox{RGB-D} observations and odometry from both AR headsets and robots.
\textbf{MotionAlign} utilizes the robot itself as a dynamic spatiotemporal landmark by combining its observed motion with communicated odometry.
By adaptively integrating dynamic motion constraints with static environmental geometry and probabilistic temporal reasoning, \textbf{MotionAlign} achieves robust spatial alignment under geometric degeneracy, asymmetric sensing perspectives, intermittent robot visibility, and accumulated localization drift.
%On a real walk, with no marker or initial click, \textbf{MotionAlign} is aligned about 6\,s after the robot begins moving.
%After that, the overlay is off by 10\,cm at the median and 21\,cm at the 90th percentile, and it is never more than 50\,cm off under any test condition.
%When a second mover is tracked within the scene and the robot is in view, the robot is correctly identified in every one of the 20 cold starts, compared to 10--13 incorrect mover selections from TCAFF~\cite{peterson2025tcaff} and 9--11 from motion alone. 
%\textbf{MotionAlign} aims to resolve many of these shortcomings with the following:

The main contributions are summarized as follows:
\begin{itemize}
\item \textbf{Learning-free motion-guided inter-frame initialization}. We formulate inter-frame initialization as a joint data association and transformation estimation problem, using the spatiotemporal consistency between anonymous dynamic observations and communicated robot odometry without fiducial markers or any prior alignment.
\item \textbf{Observability-aware motion–geometry alignment}. We characterize the observability of motion-based calibration and develop an adaptive fusion framework that integrates dynamic inter-agent observations and static environmental geometry to mitigate geometric degeneracy and localization drift under intermittent robot visibility.
\item \textbf{Multi-hypothesis ambiguity-aware alignment}. We develop a joint identity-alignment estimation framework that evaluates competing hypotheses using motion, geometric, and visibility evidence, enabling confidence-aware initialization, abstention, and recovery from incorrect robot associations and spatial transformations.
\end{itemize}

\section{Methodology}
\label{sec:methodology}

%MotionAlign can establish and maintains the spatial transformation between an augmented reality (AR) headset and a robot without fiducial markers, trained robot detectors, or shared visual SLAM maps. 
%Rather than relying on a single sensing cue, the pipeline pairs motion-to-odometry cold-start matching, complementary static-surface and dynamic alignment, and a multi-hypothesis posterior that delays commitment under ambiguity and revises early errors as new evidence arrives.

%\subsection{Problem Setup and Coordinate Frames}
\subsection{Problem Formulation}
\label{sec:problem_setup}

%Let $\mathcal{H}$ denote the headset's persistent SLAM world frame and $\mathcal{R}$ the robot's odometry frame, in which it reports its body pose $B_t = T_{\mathcal{R}\mathcal{B}}(t)$. A rigid transformation $T_{\mathcal{H}\mathcal{R}} \in SE(3)$ maps a robot-frame point to the headset frame as $\mathbf{p}^{\mathcal{H}} = T_{\mathcal{H}\mathcal{R}}\,\mathbf{p}^{\mathcal{R}}$ (homogeneous coordinates), so the robot's pose in $\mathcal{H}$ is $T_{\mathcal{H}\mathcal{R}}\,B_t$. The physical transform between the two frames is constant, but both devices' localization drifts. We therefore estimate a time-indexed effective transform $\hat{T}_{\mathcal{H}\mathcal{R}}(t)$ that is correct at the robot's current pose and absorbs the accumulated drift. It serves the current overlay; it is not a globally consistent map merge. Both devices estimate gravity, so their vertical axes agree and $T_{\mathcal{H}\mathcal{R}}$ has four degrees of freedom: a yaw $\theta$ and a translation $\boldsymbol{\tau} \in \mathbb{R}^3$. The headset separates persistent environmental geometry from moving observations using its own depth and tracking, not visual appearance. It receives the robot's odometry, timestamped on a clock synchronized over the network.

Consider a heterogeneous human--robot system consisting of a human operator equipped with an AR headset and a quadruped, each maintaining an independent localization frame.
Let $\mathcal{H}$ and $\mathcal{R}$ denote the local SLAM world frame of the AR headset and the local odometry frame of the robot, respectively.
Let $\mathcal{B}_{H}$ and $\mathcal{B}_{R}$ denote their corresponding body-fixed frames, $T_{\mathcal{H}\mathcal{R}} \in SE(3)$ represent a rigid transformation from frame $\mathcal{R}$ to frame $\mathcal{H}$.
%Accordingly, the onboard pose estimates of the headset and robot at time $t$ are denoted by $T_{\mathcal{H}\mathcal{B}_{H}}(t)$ and $B_t = T_{\mathcal{R}\mathcal{B}_{R}}(t)$, respectively.
The objective of \textbf{MotionAlign} is to estimate the inter-frame transformation $T_{\mathcal{H}\mathcal{R}}(t)$ that maps a point expressed in the robot's localization frame into the headset's localization frame: $\tilde{\mathbf{p}}^{\mathcal{H}}=T_{\mathcal{H}\mathcal{R}}(t)\tilde{\mathbf{p}}^{\mathcal{R}}$, where $\tilde{\mathbf{p}}$ denotes the homogeneous representation of a three-dimensional (3D) point.
The corresponding robot pose expressed in the headset's localization frame is: $T_{\mathcal{H}\mathcal{B}_{R}}(t)=T_{\mathcal{H}\mathcal{R}}(t)T_{\mathcal{R}\mathcal{B}_{R}}(t)$, where $B_t=T_{\mathcal{R}\mathcal{B}_R}(t)$ denotes its onboard pose estimate.
%Under the assumption that both localization systems are gravity-aligned, the relative roll and pitch between $\mathcal{H}$ and $\mathcal{R}$ are assumed to be negligible.
%Then, the inter-frame transformation is parameterized by four degrees of freedom (4-DoF):
Assuming gravity-aligned localization frames, the inter-frame transformation has four degrees of freedom (4-DoF):
\begin{equation}
    T_{\mathcal{H}\mathcal{R}}(t)=
    \begin{bmatrix}
        R_z(\theta_t) & \boldsymbol{\tau}_t \\
        \mathbf{0}^{\top} & 1
    \end{bmatrix},
    \label{eq:4dof_transform}
\end{equation}
where $\theta_t$ denotes the relative yaw angle,
$\boldsymbol{\tau}_t =
[\tau_{x,t},\tau_{y,t},\tau_{z,t}]^{\top}
\in \mathbb{R}^{3}$ denotes the relative translation, and $R_z(\theta_t)=\left[\begin{smallmatrix}\cos\theta_t & -\sin\theta_t & 0 \\\sin\theta_t &  \cos\theta_t & 0 \\0 & 0 & 1\end{smallmatrix}\right]$.
%In the absence of localization errors, the transformation between two fixed localization frames is time-invariant.
%However, independently accumulated localization errors may introduce time-varying discrepancies between the spatial representations maintained by the multiple agents.
%Instead of estimating a globally consistent transformation between potentially distorted maps, \textbf{MotionAlign} estimates an effective, time-varying transformation that maintains local spatial consistency in the vicinity of the robot.
This formulation encompasses both automatic inter-frame initialization and continuous alignment refinement during operation.

\subsection{Motion-Guided Inter-Frame Initialization}
\label{sec:cold_start}

\subsubsection{Dynamic Observation Extraction}

The AR headset integrates its depth measurements into a static environmental map $\mathcal{M}$ using its onboard localization estimates.
%Since moving objects generally occupy individual spatial regions only transiently, their observations can be removed from the static map when the underlying environmental surfaces are subsequently observed.
%Potentially dynamic observations are then extracted by identifying depth measurements that are inconsistent with the reconstructed static environment.
%Specifically, let $\mathcal{P}_k^{\mathcal{H}}$ denote the point cloud acquired by the headset at time $t_k$ and expressed in $\mathcal{H}$.
%The set of candidate dynamic points is:
Given the point cloud $\mathcal{P}_k^{\mathcal{H}}$ acquired at time $t_k$, potentially dynamic points are:
\begin{equation}
    \mathcal{D}_k=\left\{\mathbf{q} \in \mathcal{P}_k^{\mathcal{H}}\mid d(\mathbf{q},\mathcal{M})>\gamma_d\right\},
\label{eq:dynamic_extraction}
\end{equation}
where $d(\mathbf{q},\mathcal{M})$ denotes the distance between point $\mathbf{q}$ and the reconstructed static environment, and $\gamma_d = 0.10$\,m denotes the distance threshold.
The extracted points within a predefined height range above the floor are projected onto the horizontal plane and grouped into spatially connected components using a grid resolution of $0.05$\,m.
Let $\mathcal{C}_k=\left\{\mathbf{c}_{k,j}\right\}_{j=1}^{N_k}$ denote the resulting set of candidate observations at time $t_k$, $\mathbf{c}_{k,j}\in\mathbb{R}^{2}$ represent the planar center of the $j$-th connected component, and $N_k$ denote the number of candidates.
%Since this extraction process does not rely on a robot-specific appearance model or a trained detector, the resulting candidates are anonymous and may correspond to the robot, other moving agents, or inconsistencies in the static map.

%Partial visibility may introduce systematic deviations between the observed centroid and the robot's body-frame origin.
%To address this, \textbf{MotionAlign} approximates the robot using an oriented bounding cuboid with known nominal dimensions.
To compensate for centroid bias under partial visibility, \textbf{MotionAlign} approximates the robot using an oriented bounding cuboid with known nominal dimensions.
Given a preliminary alignment hypothesis, let $\mathbf{e}_i$, $i\in\{1,2\}$, denote the horizontal principal axes of the cuboid, determined from the robot's odometry heading and the hypothesized relative yaw.
For each visible face used in the correction, $\mathbf{e}_i$ is oriented toward the robot's interior.
The corresponding projection of the corrected center is estimated as:
\begin{equation}
    \mathbf{e}_i^\top\mathbf{c}_{k,j}^{\mathrm{corr}}=\operatorname*{rmin}_{\mathbf{q}\in\mathcal{S}_{k,j}}(\mathbf{e}_i^\top\mathbf{q})+\frac{d_i}{2},
\label{eq:center_correction}
\end{equation}
where $\mathcal{S}_{k,j}$ denotes the planar points of the corresponding component, $d_i$ is the nominal robot dimension along $\mathbf{e}_i$, and $\operatorname{rmin}(\cdot)$ denotes a robust minimum operator.
%This correction assumes that the observed points sufficiently represent the corresponding visible surface and that the nominal cuboid center coincides with the tracked odometry origin.

%\textit{Motion-to-odometry matching.}
%Let $\mathbf{c}_k$ denote the planar center of blob $k$ observed at time $t_k$ within a window of $W$ seconds, and let $\mathbf{p}_k$ and $\mathbf{o}_k$ denote the robot's odometry position at $t_k$ and its planar component, respectively.
%In the matching step, the planar rotation $R(\theta)$ and translation $\boldsymbol{\tau}_{xy}$ with the most blobs on the odometry path, at most one per frame, are found:
%\begin{equation}
%\label{eq:placement}
%\max_{\theta,\,\boldsymbol{\tau}_{xy}} \; \sum_k \mathbf{1}\!\left[\, \left\lVert \mathbf{c}_k - R(\theta)\,\mathbf{o}_k - \boldsymbol{\tau}_{xy} \right\rVert \le \gamma \,\right],
%\end{equation}
%where $\gamma = 25$\,cm is the inlier threshold.
%Any two blobs seen at different times determine a hypothesis, so \eqref{eq:placement} is solved with RANSAC~\cite{fischler1981random} over blob pairs, and each hypothesis is then refined by least squares on its inliers.
%Additionally, pairs are only sampled if their separation matches the distance the odometry reports between their two timestamps.
%This filters out most wrong pairs before any transformation is fitted.
%A placement only counts if it spans at least $1$\,m of travel.

\subsubsection{Motion-to-Odometry Matching}

Let $\mathbf{p}_k \in \mathbb{R}^{3}$ denote the robot's position reported by its odometry at time $t_k$, and $\mathbf{o}_k = [\mathbf{p}_k]_{xy}$ denote its planar component in $\mathcal{R}$.
%The odometry positions are temporally associated with the headset observations using their synchronized timestamps.
Within a temporal window of duration $W$, the inter-frame transformation is assumed to remain approximately constant.
For a candidate observation $\mathbf{c}_{k,j}$, its consistency with the robot's odometry under a hypothesized planar transformation is evaluated through the residual: $\mathbf{e}_{k,j}=\mathbf{c}_{k,j}-R(\theta)\mathbf{o}_k-\boldsymbol{\tau}_{xy}$, where $R(\theta)\in SO(2)$ denotes the planar rotation associated with the relative yaw $\theta$, and $\boldsymbol{\tau}_{xy}\in\mathbb{R}^{2}$ denotes the horizontal translation between $\mathcal{R}$ and $\mathcal{H}$.
The planar transformation is estimated through maximum-consensus optimization:
\begin{equation}
    \max_{\theta,\boldsymbol{\tau}_{xy}}\sum_{k\in\mathcal{K}_W}\mathbf{1}\left[\min_{1\leq j\leq N_k}\|\mathbf{e}_{k,j}\|_2\leq\gamma\right],
\label{eq:placement}
\end{equation}
where $\mathcal{K}_W$ denotes the set of observation timestamps within the window and $\gamma=0.25$\,m is the inlier threshold.
\textbf{MotionAlign} employs RANSAC~\cite{fischler1981random} to generate hypotheses from temporally distinct candidate pairs with compatible nonzero displacements.
Only hypotheses supported by a motion extent of at least $1$\,m are retained.
The associated observations, termed robot sightings, are subsequently corrected using Equation \eqref{eq:center_correction} and used to refine each hypothesis through least-squares estimation:
\begin{equation}
\label{eq:initial_refinement}
\begin{aligned}
    (\hat{\theta},\hat{\boldsymbol{\tau}}_{xy})
    =\arg\min_{\theta,\boldsymbol{\tau}_{xy}}
    \sum_{(k,j)\in\mathcal{I}}
    \|\mathbf{c}_{k,j}^{\mathrm{corr}}
    -R(\theta)\mathbf{o}_k
    -\boldsymbol{\tau}_{xy}\|_2^2,
\end{aligned}
\end{equation}
where $\mathcal{I}$ denotes the associated inlier set.

Since planar motion correspondence does not constrain vertical translation, the remaining parameter is initialized using a floor-based geometric prior:
\begin{equation}
\label{eq:vertical_initialization}
    \hat{\tau}_z=z_{\mathrm{floor}}^{\mathcal{H}}+h_{\mathcal{B}_R}-[\mathbf{p}_{k_0}]_z,
\end{equation}
where $z_{\mathrm{floor}}^{\mathcal{H}}$ denotes the estimated floor elevation at the robot's hypothesized location, $h_{\mathcal{B}_R}$ is the nominal height of its body-frame origin above the floor, and $t_{k_0}$ denotes the initialization timestamp.
The resulting initial inter-frame transformation is:
\begin{equation}
    \hat{T}_{\mathcal{H}\mathcal{R}}(t_{k_0})=
    \begin{bmatrix}
        R_z(\hat{\theta}) &
        \begin{bmatrix}
            \hat{\boldsymbol{\tau}}_{xy}\\
            \hat{\tau}_z
        \end{bmatrix}\\
        \mathbf{0}^{\top} & 1
    \end{bmatrix}.
\label{eq:initial_transform}
\end{equation}

\subsubsection{Motion Observability and Uncertainty}
\label{sec:observability}

Inspired by motion-based calibration observability analysis~\cite{brookshire2012extrinsic}, we investigate the identifiability of the planar transformation estimated through motion correspondence.
Given $N$ correctly associated observations, the measurement model is: $\mathbf{c}_k=R(\theta)\mathbf{o}_k+\boldsymbol{\tau}_{xy}+\boldsymbol{\varepsilon}_k$, where $\boldsymbol{\varepsilon}_k\sim\mathcal{N}(\mathbf{0},\sigma^2I_2)$ denotes independent and isotropic observation noise, and the odometry positions are treated as known.
For the planar transformation parameters $\boldsymbol{\xi}=[\tau_x,\tau_y,\theta]^\top$, the Fisher information matrix (FIM) is:
\begin{equation}
    \mathcal{F}_{\mathrm{mot}}=\frac{1}{\sigma^2}\sum_{k=1}^{N}J_k^\top J_k,
\label{eq:motion_information}
\end{equation}
where $J_k=[I_2,\ R(\theta)S\mathbf{o}_k]$ and $S=\left[\begin{smallmatrix}0&-1\\1&0\end{smallmatrix}\right]$ denotes the infinitesimal generator of planar rotations.
Eliminating translation through the Schur complement yields:
\begin{equation}
    \mathcal{F}_{\theta\mid\tau}=\frac{D}{\sigma^2},\quad D=\sum_{k=1}^{N}\|\mathbf{o}_k-\bar{\mathbf{o}}\|_2^2,
\label{eq:yaw_information}
\end{equation}
where $\bar{\mathbf{o}}$ denotes the centroid of the associated odometry positions.
The planar transformation is locally observable if and only if $D>0$.
%Consequently, stationary or in-place rotational motion does not constrain the relative yaw from center-position measurements alone.
In the small-noise regime, the least-squares yaw variance approaches the Cram\'er--Rao lower bound:
\begin{equation}
    \operatorname{Var}(\hat{\theta})\approx\mathcal{F}_{\theta\mid\tau}^{-1}=\frac{\sigma^2}{D}.
\label{eq:yaw_var}
\end{equation}
For $N$ observations uniformly distributed along a straight trajectory of length $L$, $D\approx NL^2/12$, yielding $\sigma_\theta\approx\sqrt{12}\sigma/(L\sqrt{N})$.

Furthermore, in the noise-free case with fixed, correct associations, a competing transformation with yaw deviation $\Delta\theta$ produces the following squared residual after optimizing its translation:
\begin{equation}
\label{eq:rotational_ambiguity}
    E(\Delta\theta)
    =4D\sin^2(\frac{\Delta\theta}{2}).
\end{equation}
In particular, $E(\pi)=4D$ for a $180^\circ$-rotated alignment.
%Therefore, increasing trajectory dispersion simultaneously improves local yaw observability and the distinguishability of rotationally ambiguous hypotheses.
%Nevertheless, local observability does not guarantee unique robot association, since different moving agents may exhibit similar trajectories.

%\subsection{Complementary Static-Surface and Dynamic Alignment}
%\subsection{Observability-Aware Motion–Geometry Fusion}
%\label{sec:static_dynamic}

%After initialization, MotionAlign continuously maintains $T_{\mathcal{H}\mathcal{R}}(t)$ by combining two complementary cues, namely the registration of the robot's depth to the walls in $\mathcal{M}$ and the sightings of the robot.

\subsection{Multi-Hypothesis Observability-Aware Alignment}
\label{sec:posterior}

\subsubsection{Joint State Representation and Prediction}

Let $c_t\in\{1,\ldots,K_t\}\cup\{\varnothing\}$ denote the association of the robot with one of the $K_t$ maintained dynamic-object tracks, where $\varnothing$ represents an unavailable or unresolved association.
The continuous alignment state is defined as: $\mathbf{x}_t=[\mathbf{r}_t^\top,\theta_t]^\top$, where $\mathbf{r}_t=[x_t,y_t]^\top$ denotes the robot's planar position in $\mathcal{H}$, $\theta_t$ denotes the relative yaw, and $s_t>0$ is an odometry scale factor compensating for systematic odometry displacement errors.
%The vertical translation $\tau_{z,t}$ is not part of the hypothesis state: it is initialized by the floor-based prior in Equation \eqref{eq:vertical_initialization} and refined through static geometric registration.
The planar translation is recovered as: $\boldsymbol{\tau}_{xy,t}=\mathbf{r}_t-R(\theta_t)\mathbf{o}_t$, preserving the rigid transformation defined in Equation \eqref{eq:4dof_transform}.

Each hypothesis is represented by: $h_{i,t}=(c_{i,t},\hat{\mathbf{x}}_{i,t},P_{i,t},w_{i,t})$, where $\hat{\mathbf{x}}_{i,t}$, $P_{i,t}$, and $w_{i,t}$ denote its state estimate, covariance, and normalized weight, respectively.
Given the measurement history $Z_{1:t}$, the joint distribution is approximated by a Gaussian mixture:
\begin{equation}
\label{eq:mixture}
\begin{aligned}
    p(c_t,\mathbf{x}_t\mid Z_{1:t})
    \approx
    \sum_{i=1}^{M_t}
    w_{i,t}\mathbf{1}[c_t=c_{i,t}]
    \mathcal{N}(\mathbf{x}_t;
    \hat{\mathbf{x}}_{i,t},P_{i,t}),
\end{aligned}
\end{equation}
where $M_t$ denotes the number of maintained hypotheses and $\sum_iw_{i,t}=1$.
%Angular differences are evaluated using wrapped yaw residuals in the local coordinates of each component.

Between consecutive updates, each hypothesis is propagated using the communicated odometry:
\begin{equation}
    \mathbf{x}_t=
    \underbrace{
    \begin{bmatrix}
        \mathbf{r}_{t-1}
        +R(\theta_{t-1})\Delta\mathbf{o}_t\\
        \theta_{t-1}
    \end{bmatrix}}_{f(\mathbf{x}_{t-1},\Delta\mathbf{o}_t)}
    +\boldsymbol{\eta}_t,
\label{eq:transition}
\end{equation}
where $\Delta\mathbf{o}_t=\mathbf{o}_t-\mathbf{o}_{t-1}$ and
$\boldsymbol{\eta}_t\sim\mathcal{N}(\mathbf{0},Q_t)$ denotes the process noise accounting for accumulated localization drift.
The predicted state and covariance are obtained through extended Kalman filter (EKF) propagation:
\begin{equation}
\begin{aligned}
    \hat{\mathbf{x}}_{i,t}^{-}
    &=f(\hat{\mathbf{x}}_{i,t-1}^{+},
    \Delta\mathbf{o}_t),\\
    P_{i,t}^{-}
    &=F_{i,t}P_{i,t-1}^{+}F_{i,t}^{\top}+Q_t,
\end{aligned}
\label{eq:ekf_predict}
\end{equation}
where $F_{i,t}=\partial f/\partial\mathbf{x}$ is the state transition Jacobian.

\subsubsection{Measurement Generation}

\paragraph{Motion-Based Measurements}

Distinct admissible motion-to-odometry placements obtained through Equation \eqref{eq:placement} generate candidate robot associations and planar transformations.
For each placement $j$, let $\bar{\mathbf{c}}_j$ and $\bar{\mathbf{o}}_j$ denote the centroids of its associated robot sightings and corresponding odometry positions.
The resulting motion measurement and its prediction under hypothesis $i$ are expressed as:
\begin{equation}
    \mathbf{z}_j^{\mathrm{mot}}=
    \begin{bmatrix}
        \bar{\mathbf{c}}_j\\
        \theta_j
    \end{bmatrix},
    \quad g_j(\mathbf{x}_t)=
    \begin{bmatrix}
        \mathbf{r}_t+s_tR(\theta_t)(\bar{\mathbf{o}}_j-\mathbf{o}_t)\\
        \theta_t
    \end{bmatrix}.
\label{eq:motion_measurement}
\end{equation}
%This formulation directly accounts for the spatial displacement between the observation centroid and the robot's current position.
Following the observability analysis, the motion measurement covariance is approximated as:
\begin{equation}
    R_{ij}^{\mathrm{mot}}=\gamma_c\hat{\sigma}_j^2\operatorname{diag}\left(\frac{1}{n_j},\frac{1}{n_j},\frac{1}{\hat{s}_{i,t}^{2}D_j}\right),
\label{eq:motion_covariance}
\end{equation}
where $n_j$ denotes the number of associated observations,
$D_j=\sum_{k\in\mathcal{I}_j}\|\mathbf{o}_k-\bar{\mathbf{o}}_j\|_2^2$ denotes trajectory dispersion, $\hat{\sigma}_j$ denotes the robust positional residual scale with a positive noise floor, and $\gamma_c\geq1$ accounts approximately for temporally correlated observation errors.
%When trajectory dispersion is insufficient for reliable yaw estimation, only the positional component of Equation \eqref{eq:motion_measurement} is used.

\paragraph{Geometry-Based Measurements}

The robot's recent depth observations are aggregated into a local point cloud $\mathcal{Q}_t^{\mathcal{R}}$ using its odometry.
Geometry-based candidates are generated through 4-DoF ICP~\cite{besl1992amethod}, initialized from multiple transformation seeds, their $180^\circ$-rotated alternatives, and previously maintained hypotheses.
Given geometric correspondences $\mathcal{G}_t$, the point-to-plane residual under hypothesis $i$ is: $e_{ij}^{\mathrm{geo}}=(\mathbf{n}_j^{\mathcal{H}})^\top([T_i\tilde{\mathbf{q}}_j^{\mathcal{R}}]_{xyz}-\mathbf{m}_j^{\mathcal{H}})$, where $\mathbf{q}_j^{\mathcal{R}}$ denotes a robot-map point, $\mathbf{m}_j^{\mathcal{H}}$ is its associated headset-map point, and $\mathbf{n}_j^{\mathcal{H}}$ represents the corresponding surface normal.

Following degeneracy-aware registration principles~\cite{tuna2025informed}, the geometric transformation increments are restricted to sufficiently observable directions.
Let $J_i^{\mathrm{geo}}$ denote the residual Jacobian with respect to $\mathbf{x}_t$.
Using a parameter normalization matrix $A$ to account for different translational and angular units, the local registration Hessian is decomposed as:
\begin{equation}
    (J_i^{\mathrm{geo}}A)^\top W_g(J_i^{\mathrm{geo}}A)=V_i\Lambda_iV_i^\top,
\label{eq:geo_eigendecomposition}
\end{equation}
where $W_g$ denotes the geometric residual weighting matrix.
Retaining eigenvectors whose eigenvalues exceed an observability threshold yields the observable basis $V_{i,o}$ and the projected Jacobian, then:
\begin{equation}
\begin{aligned}
    J_{i,o}^{\mathrm{geo}}
    &=J_i^{\mathrm{geo}}A
    V_{i,o}V_{i,o}^\top A^{-1},\\
    \mathcal{F}_i^{\mathrm{geo}}
    &=(J_{i,o}^{\mathrm{geo}})^\top
    W_gJ_{i,o}^{\mathrm{geo}}.
\end{aligned}
\label{eq:geo_information}
\end{equation}
%Consequently, weakly observable directions contribute no direct geometric measurement information rather than inducing overconfident transformation updates.
%A refined ICP proposal is retained only if its geometric inlier fraction does not decrease.

\paragraph{Hypothesis Generation}

%Each motion or geometric candidate is associated with a compatible dynamic-object track, or $\varnothing$ if none is available.
%Candidates outside the association-compatible Mahalanobis gating regions of existing components initialize new hypotheses.
%Each new component inherits the candidate alignment, a positive odometry scale prior, and a covariance reflecting its directional observability.
%The total hypothesis birth mass is distributed across distinct associations and placements to reduce sensitivity to the number of generated candidates.
%Previously observed tracks can be retained during temporary occlusion, while new association hypotheses can be introduced when compatible observations become available.
Motion and geometric candidates are assigned compatible tracks or $\varnothing$.
Candidates outside the association-compatible Mahalanobis gates of existing components initialize new hypotheses with candidate-specific means and covariances reflecting directional uncertainty.
The total hypothesis birth mass is distributed across distinct associations and placements to reduce sensitivity to proposal multiplicity.
Previously observed tracks may be retained during temporary occlusion.

\subsubsection{Multi-Modal Evidence Evaluation}

Each hypothesis is evaluated using motion consistency, static geometric consistency, and visibility-aware negative evidence:
\begin{equation}
w^+_{i,t} = \frac{w^-_{i,t}\, L^{\text{mot}}_{i,t}\, L^{\mathrm{geo}}_{i,t}\, L^{\text{neg}}_{i,t}}{\sum_{i'=1}^{M_t} w^-_{i',t}\, L^{\text{mot}}_{i',t}\, L^{\mathrm{geo}}_{i',t}\, L^{\text{neg}}_{i',t}}.
\label{eq:weights}
\end{equation}

\paragraph{Motion Evidence}

The motion evidence aggregates the support of association-compatible measurements:
\begin{equation}
\begin{aligned}
    L_{i,t}^{\mathrm{mot}}=1+\sum_{j\in\mathcal{A}_{i,t}}\frac{e^{\lambda_j}}{\pi_{c,d_j}}\mathcal{N}(\boldsymbol{\nu}_{ij};\mathbf{0},S_{ij}),
\end{aligned}
\label{eq:bayes}
\end{equation}
where $\mathcal{A}_{i,t}$ denotes the compatible measurement set, $\boldsymbol{\nu}_{ij}=\mathbf{z}_j^{\mathrm{mot}}-g_j(\hat{\mathbf{x}}_{i,t}^{-})$, and $S_{ij}=H_{ij}P_{i,t}^{-}H_{ij}^{\top}+R_{ij}^{\mathrm{mot}}$, with $H_{ij}=\partial g_j/\partial\mathbf{x}$.
The clutter density $\pi_{c,d_j}$ is defined in the corresponding $d_j$-dimensional measurement space.
The relative log-support is $\lambda_j=u_j-\max_{j'}u_{j'}$, where $u_j=\beta_m n_j^{\mathrm{new}}/n_{\max}^{\mathrm{new}}+\bar{b}_j$.
Here, $n_j^{\mathrm{new}}$ denotes the number of newly associated observations, and $\bar{b}_j$ denotes their mean shape-compatibility score. %which penalizes observations exceeding the nominal robot dimensions.

\paragraph{Geometric Evidence}

The geometric consistency of each hypothesis is evaluated using the fraction of newly acquired depth points consistent with the headset map:
\begin{equation}
    f_{i,t}=\frac{1}{|\mathcal{Q}_t^{\mathrm{new}}|}\sum_{\mathbf{q}\in\mathcal{Q}_t^{\mathrm{new}}}\mathbf{1}\left[d(T_i\tilde{\mathbf{q}},\mathcal{M})\leq\gamma_g\right].
\label{eq:wall_inlier_fraction}
\end{equation}
The corresponding geometric evidence factor is:
\begin{equation}
L_{i,t}^{\mathrm{geo}}=\exp[\beta_g(f_{i,t}-f_{\max,t})],
%\label{eq:wall}
\end{equation}
where $\beta_g$ controls the sensitivity to geometric consistency and $f_{\max,t}=\max_i f_{i,t}$.
%This factor penalizes motion-consistent hypotheses that incorrectly place the robot's environmental observations within $\mathcal{H}$.

\paragraph{Visibility-Aware Negative Evidence}

Let $v_{i,t}\in[0,1]$ denote the visible fraction of the nominal robot cuboid under hypothesis $i$, accounting for the headset's field of view, valid depth range, and occlusion.
Let $m_{i,t}\in\{0,1\}$ indicate whether dynamic observations occupy the predicted robot region.
The negative evidence factor is:
\begin{equation}
    L_{i,t}^{\mathrm{neg}}=1-P_Dv_{i,t}(1-m_{i,t}),
\label{eq:negative_evidence}
\end{equation}
where $P_D$ denotes the effective detection probability under conditions in which the robot is expected to generate detectable foreground observations.

\subsubsection{Observability-Aware State Refinement}
\label{sec:static_dynamic}

\paragraph{State Refinement}

Under a locally linearized model with approximately uncorrelated measurement errors, the continuous state is refined in information form:
\begin{equation}
\begin{aligned}
    (P_{i,t}^{+})^{-1}
    &=(P_{i,t}^{-})^{-1}+\mathcal{F}_i^{\mathrm{mot}}+\mathcal{F}_i^{\mathrm{geo}},\\
    \hat{\mathbf{x}}_{i,t}^{+}
    &=\hat{\mathbf{x}}_{i,t}^{-}+P_{i,t}^{+}(\mathbf{b}_i^{\mathrm{mot}}+\mathbf{b}_i^{\mathrm{geo}}),
\end{aligned}
\label{eq:fusion}
\end{equation}
where $\mathcal{F}_i^{\mathrm{mot}}=H_i^\top(R_i^{\mathrm{mot}})^{-1}H_i$, $\mathbf{b}_i^{\mathrm{mot}}=H_i^\top(R_i^{\mathrm{mot}})^{-1}\boldsymbol{\nu}_i$, and $\mathbf{b}_i^{\mathrm{geo}}=-(J_{i,o}^{\mathrm{geo}})^\top W_g\mathbf{e}_i^{\mathrm{geo}}$.

While the motion evidence in Equation \eqref{eq:bayes} aggregates multiple association-compatible candidates, continuous state refinement adopts a maximum-a-posteriori (MAP) association:
\begin{equation}
    j_i^\star=\arg\max_{j\in\mathcal{A}_{i,t}}\underbrace{\frac{e^{\lambda_j}}{\pi_{c,d_j}}\mathcal{N}(\boldsymbol{\nu}_{ij};\mathbf{0},S_{ij})}_{\mathcal{L}_{ij}},
\label{eq:map_association}
\end{equation}
with $H_i=H_{ij_i^\star}$, $R_i^{\mathrm{mot}}=R_{ij_i^\star}^{\mathrm{mot}}$ and $\boldsymbol{\nu}_i=\boldsymbol{\nu}_{ij_i^\star}$.
If no compatible candidate is available or the selected candidate provides less support than the clutter alternative, i.e., $\mathcal{L}_{ij_i^\star}<1$, the motion update is omitted by setting $\mathcal{F}_i^{\mathrm{mot}}=\mathbf{0}$ and $\mathbf{b}_i^{\mathrm{mot}}=\mathbf{0}$.
%This hard-association approximation improves computational efficiency but may underestimate state uncertainty when multiple associations remain plausible.
%All information matrices and innovations are evaluated in the same state coordinates around the predicted component mean, and the odometry scale is constrained to remain positive.

Since both measurement information matrices are positive semidefinite, their joint null space satisfies:
\begin{equation}
\begin{aligned}
    \ker(\mathcal{F}_i^{\mathrm{mot}}+\mathcal{F}_i^{\mathrm{geo}})=\ker(\mathcal{F}_i^{\mathrm{mot}})\cap\ker(\mathcal{F}_i^{\mathrm{geo}}).
\end{aligned}
\label{eq:complementary_observability}
\end{equation}
This relationship characterizes complementary local observability: transformation directions insufficiently constrained by one measurement source may become observable through the other.
When either measurement source becomes unavailable, its corresponding information and innovation contributions are omitted from Equation \eqref{eq:fusion}.
If neither source provides informative measurements, the state evolves according to Equation \eqref{eq:ekf_predict}, with uncertainty propagated through the process model.

\paragraph{Visibility-Aware Positional Correction}

Let $\hat{T}^{\mathrm{geo}}(t)$ denote the transformation obtained by refining the predicted state of the committed hypothesis using only the current geometric measurements, i.e., applying Equation \eqref{eq:fusion} with $\mathcal{F}_i^{\mathrm{mot}}=\mathbf{0}$ and $\mathbf{b}_i^{\mathrm{mot}}=\mathbf{0}$.
Given the corrected robot sightings $\mathcal{I}_t$ associated with the committed track within the preceding $4$\,s, the planar correction is estimated as:
\begin{equation}
    \boldsymbol{\delta}_t=\operatorname*{median}_{k\in\mathcal{I}_t}\left(\mathbf{c}_k^{\mathrm{corr}}-[\hat{T}^{\mathrm{geo}}(t)\tilde{\mathbf{p}}_k]_{xy}\right),
\label{eq:delta}
\end{equation}
where the median is evaluated component-wise.

To suppress short-window fluctuations, the correction is independently filtered along longitudinal and lateral corridor axes $\mathbf{a}_{\parallel}$ and $\mathbf{a}_{\perp}$, obtained from the principal horizontal direction of $\mathcal{M}$.
For each axis $a\in\{\parallel,\perp\}$, a scalar Kalman filter maintains the correction $\bar{\delta}_{a,t}$ with variance: $p_{a,t}^{-}=p_{a,t-1}^{+}+(\kappa\ell_t)^2+\sigma_q^2$, where $\ell_t$ denotes the distance traveled since the preceding filter update.
Given a new measurement $z_{a,t}=\mathbf{a}_a^\top\boldsymbol{\delta}_t$, the measurement noise standard deviation is estimated as:
\begin{equation}
    \rho_{a,t}=\max\left(\rho_{\min},\frac{1.4826}{\sqrt{2}}\operatorname{MAD}(\Delta z_a)\right),
\label{eq:hold}
\end{equation}
where $\Delta z_a$ denotes the differences between consecutive available directional corrections, and the median absolute deviation (MAD) is evaluated over the most recent $30$ corrections.
The correction is subsequently refined through a scalar Kalman update with measurement variance $\rho_{a,t}^2$.

% ---- Fig. 2: the real walk (figures/fig_real_walk.pdf) ----
\begin{figure*}[ht!]
  \centering
  \includegraphics[width=\textwidth]{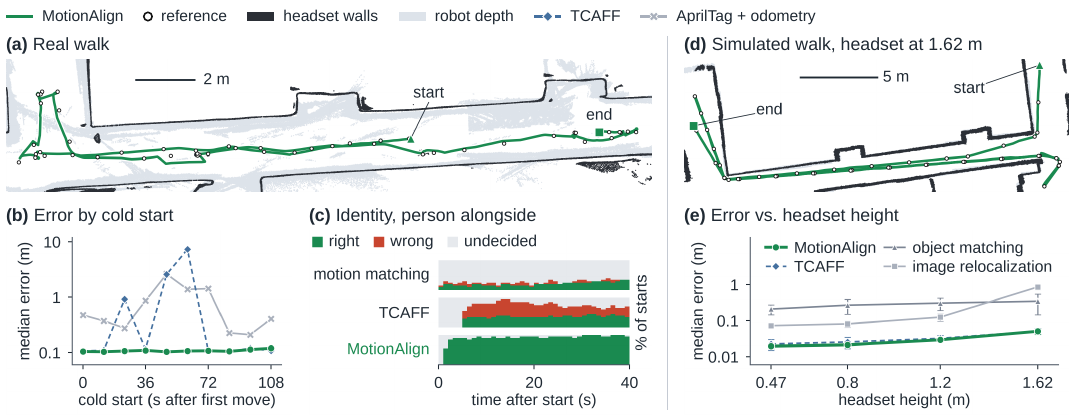}
  \caption{Spatial alignment performance in real-world and simulated walking scenarios.     
    \textit{Real-world experiments}:
    (a) Alignment of the robot's depth observations with the headset's static map using \textbf{MotionAlign}, with the estimated robot trajectory compared against AprilTag-based reference positions.
    (b) Median overlay error from each of $10$ cold starts along the walk, one every $12$\,s from the robot's first move, each run scored from its first output.
    (c) Share of 20 cold starts that are right, wrong or undecided over time, with a synthetic person beside the robot.
    \textit{Simulated experiments}:
    (d) Representative simulated walking scenario with a headset height of $1.62$\,m.
    (e) Median overlay error across headset heights, mean and standard deviation over the three routes.}
\label{fig:walk}
\end{figure*}

Let $\mathbf{r}_t^{\mathrm{geo}}=[\hat{T}^{\mathrm{geo}}(t)\tilde{\mathbf{p}}_t]_{xy}$ denote the geometry-refined planar position.
When reliable sightings are available, the instantaneous correction $\boldsymbol{\delta}_t$ is applied to the output position, while its filtered counterpart is maintained for subsequent occlusion.
Otherwise, the filtered corrections are retained with direction-dependent attenuation:
\begin{equation}
\begin{aligned}
    \hat{\mathbf{r}}_t^{\mathrm{out}}
    &=\mathbf{r}_t^{\mathrm{geo}}+
    \begin{cases}
        \boldsymbol{\delta}_t,
        & \text{with sightings},\\
        \boldsymbol{\delta}_t^{\mathrm{hold}},
        & \text{otherwise},
    \end{cases}\\
    \boldsymbol{\delta}_t^{\mathrm{hold}}
    &=\bar{\delta}_{\parallel,t}\mathbf{a}_{\parallel}+\frac{\varsigma_{\perp}^2}{\varsigma_{\perp}^2+p_{\perp,t}}\bar{\delta}_{\perp,t}\mathbf{a}_{\perp},
\end{aligned}
\label{eq:hold_output}
\end{equation}
where $\varsigma_{\perp}$ denotes the robust empirical dispersion of historical lateral corrections.
%As the propagated uncertainty increases during occlusion, the lateral correction is progressively attenuated toward the geometrically constrained estimate, whereas the longitudinal correction is retained to preserve positional information along the geometrically degenerate direction.
%The uncertainty associated with the retained longitudinal correction nevertheless continues to increase.
%This asymmetric correction strategy exploits complementary directional observability to maintain spatial consistency under intermittent robot visibility.

\subsubsection{Confidence-Aware Commitment and Recovery}

Let $\mathcal{B}_i$ denote an acceptable alignment neighborhood centered at $\hat{\mathbf{x}}_{i,t}^{+}$: $\|\mathbf{r}-\hat{\mathbf{r}}_{i,t}^{+}\|_2\leq\eta_p$ and $|\operatorname{wrap}(\theta-\hat{\theta}_{i,t}^{+})|\leq\eta_\theta$, where $\eta_p$ and $\eta_\theta$ denote the acceptable planar position and yaw deviations, respectively.
The joint association-alignment confidence is defined as:
\begin{equation}
\begin{aligned}
    C_{i,t}=\sum_{l:c_{l,t}=c_{i,t}}w_{l,t}^{+}\int_{\mathcal{B}_i}\mathcal{N}(\mathbf{x};\hat{\mathbf{x}}_{l,t}^{+},P_{l,t}^{+})\mathrm{d}\mathbf{x}.
\end{aligned}
\label{eq:joint_commitment_probability}
\end{equation}
Inspired by sequential probability testing~\cite{wald1945sequential}, \textbf{MotionAlign} selects the non-null hypothesis $i^\star=\arg\max_{i:c_{i,t}\neq\varnothing}C_{i,t}$ and commits to its alignment when $C_{i^\star,t}\geq1-\epsilon$, where $\epsilon$ denotes the nominal confidence tolerance.
%This criterion accounts for both robot association ambiguity and uncertainty across competing spatial transformations.
Since the evidence updates are approximate and the hypothesis set evolves over time, $\epsilon$ does not constitute a guaranteed false-commitment rate.

The committed state directly determines the final inter-frame transformation:
\begin{equation}
    \hat{T}_{\mathcal{H}\mathcal{R}}(t)=
    \begin{bmatrix}
        R_z(\hat{\theta}_t)&
        \begin{bmatrix}
            \hat{\mathbf{r}}_t-R(\hat{\theta}_t)\mathbf{o}_t\\
            \hat{\tau}_{z,t}
        \end{bmatrix}\\
        \mathbf{0}^{\top}&1
    \end{bmatrix}.
\label{eq:output}
\end{equation}
where the planar position follows Equation \eqref{eq:hold_output}, yaw is obtained from the committed posterior, and vertical translation is provided by geometric registration.

\textbf{MotionAlign} abstains from initialization until sufficient joint confidence is established.
After commitment, the accepted hypothesis is continuously propagated and refined through complementary motion-geometry measurements.
When an alternative hypothesis satisfies the commitment criterion, both the robot association and alignment state are reconsidered, enabling recovery from incorrect associations and spatial transformations.
During periods of insufficient evidence, alignment revision is deferred while the uncertainty of the maintained estimate is propagated.
%\subsubsection{Coupling to the Output}
%After commitment, the posterior acts on $\hat{T}_{\mathcal{H}\mathcal{R}}(t)$ in four ways.
%(i) The committed component initializes $T^{\mathrm{geo}}$: its yaw, its planar translation by~\eqref{eq:state_translation}, and $\hat{\tau}_z$ by~\eqref{eq:vertical_initialization}.
%(ii) Its scale $\hat{s}$ scales every odometry displacement used in Secs.~\ref{sec:cold_start} and~\ref{sec:static_dynamic}.
%(iii) The committed identity determines the sightings in~\eqref{eq:delta}; if another identity later passes the test, the sightings switch with it.
%(iv) No transform is output until $C_t\geq1-\epsilon$.
%The posterior's yaw is not fused into $T^{\mathrm{geo}}$ afterwards: the walls constrain yaw more tightly than short sighting windows (Sec.~\ref{sec:observability}), and keeping the information flow one-way prevents a mistaken identity from deforming the geometry-only estimate.

\section{Experiments}
\label{sec:experiments}

\begin{table*}[!t]
\centering
\caption{Spatial alignment performance in the real-world walking scenario ($3{,}056$ tag sightings). Overlay error in meters, median / 90th percentile, at the robot and $5$\,m ahead of it; heading error in degrees (median); ``$>$0.5'' counts sightings with the robot drawn more than $0.5$\,m off. Start: seconds from the robot's first motion to the first output (for marker methods, the end of the $10$\,s tag fit). Past and Person alongside add a person walking past or beside the robot, and Hidden withholds the robot's sightings for $10$ or $20$ of every $30$\,s; methods that do not use the sightings are unaffected by either, so their values repeat. The Nominal and Person alongside columns pool $10$ cold starts $12$\,s apart along the walk, so their ``$>$0.5'' is a percentage of sightings. Best in bold.}
\label{tab:main}
\setlength{\tabcolsep}{2.5pt}
\footnotesize
\begin{tabular}{lcccccccccccc}
\toprule
& & & \multicolumn{4}{c}{Nominal} & Past & \multicolumn{2}{c}{Person Alongside} & Hidden 10/30\,s & \multicolumn{2}{c}{Hidden 20/30\,s} \\
\cmidrule(lr){4-7}\cmidrule(lr){8-8}\cmidrule(lr){9-10}\cmidrule(lr){11-11}\cmidrule(l){12-13}
Method & Marker & Start & Robot & 5\,m & Yaw & $>$0.5 & $>$0.5 & Robot & $>$0.5 & Robot & Robot & 5\,m \\
\midrule
Tag on the robot (reference) & tag & 10 & 0.05 / 0.20 & 0.19 / 0.37 & 1.77 & 0\% & -- & -- & -- & 0.12 / 0.30 & 0.18 / 0.37 & 0.28 / 0.40 \\
\midrule
One-time alignment + odometry & tag & 10 & 0.40 / 1.79 & 0.48 / 1.87 & 2.04 & 34.6\% & 34.6\% & 0.40 / 1.79 & 34.6\% & 0.40 / 1.79 & 0.40 / 1.79 & 0.48 / 1.87 \\
Geometric ICP & tag & 10 & 0.23 / 0.44 & 0.31 / 0.49 & 1.66 & 2.5\% & 2.5\% & 0.23 / 0.44 & 2.5\% & 0.23 / 0.44 & 0.23 / 0.44 & 0.31 / 0.49 \\
Geometric Degeneracy Aware & tag & 10 & 0.24 / 0.54 & 0.33 / 0.60 & 1.77 & 11.7\% & 11.7\% & 0.24 / 0.54 & 11.7\% & 0.24 / 0.54 & 0.24 / 0.54 & 0.33 / 0.60 \\
Motion matching & tag & 10 & 0.12 / 0.21 & 0.22 / 0.52 & 2.04 & 0\% & 0 & 0.18 / 1.01 & 16.7\% & 0.15 / 0.26 & 0.18 / 0.40 & 0.24 / 0.65 \\
Geometry + motion & tag & 10 & 0.10 / 0.21 & 0.21 / 0.38 & 1.77 & 0\% & 0 & 0.18 / 0.99 & 21.6\% & 0.13 / 0.25 & 0.15 / 0.59 & 0.26 / 0.66 \\
\midrule
Geometry + motion & none & 10 & 0.11 / 0.22 & 0.23 / 0.50 & 1.88 & \textbf{0\%} & \textbf{0} & 0.23 / 1.19 & 35.3\% & \textbf{0.13} / \textbf{0.25} & 0.17 / 0.61 & 0.28 / 0.65 \\
TCAFF & none & 11 & 0.14 / 3.10 & 0.26 / 4.00 & 2.44 & 24.5\% & \textbf{0} & 0.67 / 1.15 & 54.8\% & \textbf{0.13} / 0.31 & \textbf{0.16} / 0.41 & 0.28 / \textbf{0.46} \\
MotionAlign w/o filtered hold & none & \textbf{6} & \textbf{0.10} / \textbf{0.20} & 0.21 / \textbf{0.38} & \textbf{1.71} & \textbf{0\%} & \textbf{0} & \textbf{0.10} / \textbf{0.21} & \textbf{0\%} & \textbf{0.13} / \textbf{0.25} & 0.17 / 0.50 & 0.28 / 0.55 \\
MotionAlign w/o geometry & none & \textbf{6} & \textbf{0.10} / \textbf{0.20} & \textbf{0.20} / \textbf{0.38} & 1.74 & \textbf{0\%} & \textbf{0} & \textbf{0.10} / \textbf{0.21} & \textbf{0\%} & 0.14 / \textbf{0.25} & \textbf{0.16} / \textbf{0.36} & \textbf{0.27} / 0.47 \\
\textbf{MotionAlign} & none & \textbf{6} & \textbf{0.10} / \textbf{0.20} & 0.21 / \textbf{0.38} & \textbf{1.71} & \textbf{0\%} & \textbf{0} & \textbf{0.10} / \textbf{0.21} & \textbf{0\%} & 0.14 / \textbf{0.25} & \textbf{0.16} / \textbf{0.36} & \textbf{0.27} / 0.47 \\
\bottomrule
\end{tabular}

\vspace{1.6em}

% ---- Table 3 (right column): identity from many starts (mslam.experiments.identity_starts) ----
% (no blank line between the two minipages, or Table 3 drops below Table 2)
% Captions in one row and tabulars in the next, so the two top rules line up
% whatever the caption lengths (no blank line inside a row).
\begin{minipage}[t]{0.45\textwidth}
\centering
\caption{Initialization reliability under association ambiguity with synthetic competing movers. Entries count the cold starts, out of $20$, whose first commitment was wrong (over $0.5$\,m from the tag track); starts are $6$\,s apart on the real walk, each followed for $40$\,s, with every method starting markerless. TCAFF runs in our pipeline on the same candidates. Fewest in bold. $^{\dagger}$One person beside; robot hidden $10$ of every $30$\,s. Best in bold.}
\label{tab:identity}
\end{minipage}\hfill
\begin{minipage}[t]{0.527\textwidth}
\centering
\caption{Overlay error (m) in the simulated hallway by headset height: median / 90th percentile. Medians are averaged over three routes; the 90th percentile pools every frame of the three routes. All rows except TCAFF and \textbf{MotionAlign} start from a perfect initial alignment, held until a method's first fix. Best in bold.}
\label{tab:height}
\end{minipage}

\begin{minipage}[t]{0.45\textwidth}
\footnotesize
\setlength{\tabcolsep}{0pt}
\begin{tabular*}{\linewidth}[t]{@{\extracolsep{\fill}}lcccccc}
\toprule
 & \multicolumn{3}{c}{\# People beside} & \multicolumn{2}{c}{Robot-sized} & Robot \\
\cmidrule{2-4}\cmidrule{5-6}
Method & \makebox[1.65em]{0} & \makebox[1.65em]{1} & \makebox[1.65em]{2} & beside & behind & hidden$^{\dagger}$ \\
\midrule
Motion matching & \textbf{0} & 9 & 9 & 9 & 11 & 18 \\
TCAFF & \textbf{0} & 12 & 13 & 10 & 11 & 12 \\
MotionAlign w/o geometry & \textbf{0} & \textbf{0} & \textbf{0} & 10 & 10 & \textbf{5} \\
\textbf{MotionAlign (Ours)} & \textbf{0} & \textbf{0} & \textbf{0} & \textbf{0} & \textbf{0} & \textbf{5} \\
\bottomrule
\end{tabular*}
\end{minipage}\hfill
% ---- Table 2 (left column): height ablation ----
\begin{minipage}[t]{0.527\textwidth}
\footnotesize
\setlength{\tabcolsep}{0pt}
% each height is a median / p90 pair aligned on the slash
\begin{tabular*}{\linewidth}[t]{@{}l@{\extracolsep{\fill}}r@{\extracolsep{0pt}\,/\,}l@{\extracolsep{\fill}}r@{\extracolsep{0pt}\,/\,}l@{\extracolsep{\fill}}r@{\extracolsep{0pt}\,/\,}l@{\extracolsep{\fill}}r@{\extracolsep{0pt}\,/\,}l@{}}
\toprule
Method & \multicolumn{2}{c}{0.47~m} & \multicolumn{2}{c}{0.8~m} & \multicolumn{2}{c}{1.2~m} & \multicolumn{2}{c}{1.62~m} \\
\midrule
% One click + odometry & 3.35 / 7.7 & 3.35 / 7.7 & 3.35 / 7.7 & 3.35 / 7.7 \\
% One click + SLAM & 0.270 / 0.53 & 0.270 / 0.53 & 0.270 / 0.53 & 0.270 / 0.53 \\
% Geometric matching & 0.069 / 0.19 & 0.074 / 0.19 & 0.078 / 0.21 & 0.087 / 0.21 \\
% Image relocalisation & 0.073 / 0.16 & 0.082 / 0.35 & 0.125 / 1.5 & 0.86 / 10.3 \\
% Object matching (ROMAN) & 0.209 / 0.45 & 0.268 / 0.56 & 0.306 / 0.74 & 0.345 / 7.9 \\
One-time + odometry
  & 3.35 & 7.72 & 3.35 & 7.72
  & 3.35 & 7.72 & 3.35 & 7.72 \\
One-time + SLAM
  & 0.27 & 0.53 & 0.27 & 0.53
  & 0.27 & 0.53 & 0.27 & 0.53 \\
Geometric ICP
  & 0.07 & 0.19 & 0.07 & 0.19
  & 0.08 & 0.21 & 0.09 & 0.21 \\
Geometric RANSAC + ICP
  & 0.35 & 18.07 & 1.02 & 19.76
  & 0.86 & 18.77 & 1.06 & 18.08 \\
% Geometric matching & 0.07 / 0.19 & 0.07 / 0.19 & 0.08 / 0.21 & 0.09 / 0.21 \\
Image relocalization
  & 0.07 & 0.16 & 0.08 & 0.35
  & 0.12 & 1.52 & 0.86 & 10.28 \\
Object matching
  & 0.21 & 0.45 & 0.27 & 0.56
  & 0.31 & 0.74 & 0.34 & 7.89 \\
TCAFF
  & \textbf{0.02} & \textbf{0.07} & 0.03 & 0.07
  & \textbf{0.03} & \textbf{0.08} & \textbf{0.05} & \textbf{0.09} \\
\textbf{MotionAlign} & \textbf{0.02} & 0.08 & \textbf{0.02} & \textbf{0.06} & \textbf{0.03} & \textbf{0.08} & \textbf{0.05} & 0.10 \\
% Mutual relative sensing & \multicolumn{4}{c}{infeasible (Sec.~\ref{sec:baselines})} \\
\bottomrule
\end{tabular*}
\end{minipage}
\end{table*}

\subsection{Setup}
\label{sec:setup}

\subsubsection{Experimental Scenarios}
We evaluate in a real-world and a simulated walking scenario.
In the real walk, an operator wearing a Meta Quest~3 headset follows a Unitree Go2 quadruped through indoor corridors for $160$\,s.
The robot streams depth from an Intel RealSense D435i camera and its leg odometry, time-synchronized with the headset over the network, and a common robot-specific odometry scale correction of 1.2 is applied to all methods.
Two independent references serve as ground truth,
and neither is an input to any markerless method. Position
comes from an AprilTag on the robot’s back seen in the
headset’s colour camera, and heading comes from
the robot’s L1 LiDAR, localized in an iPhone 15 Pro scan of the
hallway. Errors are scored at the 3,056 tag sightings from $10$\,s
after the robot first moves, at the robot and at a point $5$\,m ahead
of it, where a heading error shows.
Each method is started cold every $12$\,s along the walk and scored from its first output to the end of the walk.
Two stress tests reuse the same recording: association ambiguity, with synthetic movers added (a person passing the robot, one or two people keeping pace $0.9$\,m beside it, or a robot-sized mover beside it or $1.2$\,m behind it), and intermittent visibility, with the robot's sightings withheld for $10$ or $20$ of every $30$\,s.
In simulation, the same corridor scan is rendered in Habitat~\cite{savva2019habitat} along three robot routes of $60$ to $89$\,m, with the headset at $0.47$, $0.80$, $1.20$, and $1.62$\,m, from the robot's camera height to a standing person's eye height; the headset's localization is drift-free, its depth is used up to $2$\,m, and the robot is the only mover.

\subsubsection{Baselines}
All methods estimate the same 4-DoF $\hat{T}_{\mathcal{H}\mathcal{R}}(t)$.
\emph{One-time alignment + odometry / SLAM} represents manual or fiducial-assisted calibration~\cite{olson2011apriltag}: the transformation is fitted once, from the AprilTag over the first $10$\,s on the real walk and from a perfect initial alignment in simulation, and the robot is then placed by its leg odometry or by our RGB-D SLAM, without further inter-frame refinement; \emph{Tag on the robot} instead keeps observing the tag and serves as a reference.
\emph{Geometric matching} registers the robot's recent depth to the headset's static map with 4-DoF point-to-plane ICP~\cite{besl1992amethod}.
On the real walk, it re-registers the last $15$\,s of depth every $2$\,s, tracking from the tag fit, either in all directions (\emph{Geometric ICP}) or only along directions constrained by the walls (\emph{Degeneracy Aware}~\cite{tuna2025informed}); in simulation, it registers the last $25$\,s every $5$\,s, either tracking from a perfect initial alignment (\emph{Geometric ICP}) or from scratch with FPFH~\cite{rusu2009fast} and RANSAC~\cite{fischler1981random} before ICP (\emph{Geometric RANSAC + ICP}), accepting a result when at least $30\%$ of the points fit the map.
\emph{Image relocalization} localizes one headset image per second against the robot's earlier images with hloc~\cite{sarlin2019coarse}, following the cross-device protocol of CroCoDL~\cite{blum2025crocodl}, and \emph{object matching} registers the two agents' open-set object submaps with ROMAN~\cite{peterson2024roman}; each new fix replaces the transformation, and both are evaluated in simulation only.
In simulation, these scene-matching baselines place the robot by our SLAM, and before a method's first output the initial alignment is held, so every frame is scored.
\emph{TCAFF}~\cite{peterson2025tcaff} replaces only the multi-hypothesis stage of \textbf{MotionAlign}: it filters the same motion-matched placements over time and is followed by the same refinement, isolating the effect of temporal ambiguity resolution.
The ablations remove components of \textbf{MotionAlign}: \emph{motion matching} runs motion-to-odometry matching alone as a tracker; \emph{geometry + motion} adds geometric registration and sighting corrections without the multi-hypothesis stage, started from the tag or, markerless, from motion matching; and \emph{w/o filtered hold} and \emph{w/o geometry} remove the filtered correction and the geometric evidence, respectively.
In Table~\ref{tab:identity}, every method starts markerless and chooses among the same motion-matched candidates.

\subsubsection{Evaluation Metrics}
We evaluate spatial alignment accuracy using the \emph{overlay error}: the distance between where the headset draws the robot under the estimated $\hat{T}_{\mathcal{H}\mathcal{R}}(t)$ and where the robot truly is.
It is evaluated at the robot's reference position and at a point $5$\,m ahead of the robot, where heading errors dominate, and we report its median and 90th percentile over all scored timestamps: every AprilTag sighting on the real walk and every frame in simulation.
We also report the median absolute relative yaw error, the fraction of sightings with the robot placed more than $0.5$\,m off, and the \emph{start time}, from the onset of robot motion to the method's first output.
For initialization reliability (Table~\ref{tab:identity}), a cold start counts as an incorrect commitment if its first output places the robot more than $0.5$\,m from the tag track.

\subsection{Results}
\label{sec:quantitative}

\subsubsection{Alignment Accuracy (Table~\ref{tab:main}, Fig.~\ref{fig:walk}(a--b))}
Without fiducial markers or manual initialization, \textbf{MotionAlign} produces its first alignment $6$\,s after the onset of robot motion, compared with $10$\,s for the tag-based initialization and $11$\,s for TCAFF.
Across $10$ cold starts, it achieves median and 90th-percentile overlay errors of $0.10$ and $0.20$\,m at the robot, comparable to the tag-initialized ablations, and never places the robot more than $0.5$\,m off; the transformed robot depth coincides with the headset's static map, and the estimated trajectory agrees with the AprilTag reference (Fig.~\ref{fig:walk}(a)).
Degeneracy-aware geometric matching reaches $0.24$/$0.54$\,m, as the corridor walls do not constrain the longitudinal position, while AprilTag + odometry reaches $0.40$/$1.79$\,m, its median ranging from $0.21$ to $2.64$\,m depending on when it is fitted (Fig.~\ref{fig:walk}(b)).
Even with a single mover, rotated and shifted alignments fit the corridor nearly as well as the true one: in $3$ of $10$ cold starts, TCAFF commits to a heading off by $29$ to $111^\circ$ without recovery, raising the median of those starts to $0.92$--$7.33$\,m and its pooled 90th percentile to $3.10$\,m.
\textbf{MotionAlign} commits to no such alignment and stays at $0.10$--$0.12$\,m from every start.

\subsubsection{Association Ambiguity (Tables~\ref{tab:main}--\ref{tab:identity}, Fig.~\ref{fig:walk}(c))}
A person walking past the robot does not disturb any markerless method.
With a pedestrian moving alongside the robot, tag-started motion matching and geometry + motion intermittently track the pedestrian ($0.18$/$1.01$ and $0.18$/$0.99$\,m), and TCAFF initializes on the pedestrian in $7$ of the $10$ cold starts of Table~\ref{tab:main} ($0.67$/$1.15$\,m), while \textbf{MotionAlign} stays at $0.10$/$0.21$\,m.
To test the identity decision itself, Table~\ref{tab:identity} uses $20$ cold starts, $6$\,s apart.
With one or two people beside the robot, motion matching and TCAFF initially commit to a pedestrian in $9$ and $12$--$13$ starts, respectively, and TCAFF rarely revises these commitments (in $3$ of its $12$ incorrect starts with one person, after $24$\,s or more; $137$ of $267$ outputs incorrect, Fig.~\ref{fig:walk}(c)), whereas \textbf{MotionAlign} identifies the robot in a median of $1$--$2.5$\,s from each cold start, with no incorrect commitments; with the robot in view, none of its outputs is wrong in any condition.
A robot-sized distractor renders shape compatibility uninformative: without geometric evidence, \textbf{MotionAlign} commits to the distractor in $10$ of $20$ starts, but with geometric evidence it does not, because associating the robot with the distractor displaces the robot's own depth observations from the headset's static map.

\subsubsection{Intermittent Visibility (Tables~\ref{tab:main}--\ref{tab:identity})}
With robot sightings withheld for $10$ of every $30$\,s, \textbf{MotionAlign} maintains $0.14$/$0.25$\,m; with $20$ of every $30$\,s withheld, it maintains $0.16$/$0.36$\,m, comparable to the tag on the robot under the same schedule ($0.18$/$0.37$\,m), while removing the filtered hold increases the 90th-percentile error to $0.50$\,m.
When intermittent visibility combines with a pedestrian alongside the robot, the initial commitment of \textbf{MotionAlign} is incorrect in $5$ of $20$ starts, compared with $12$ for TCAFF and $18$ for motion matching; however, \textbf{MotionAlign} recovers the correct association in all five, within $2$--$16$\,s, whereas TCAFF recovers in none of its $12$.

\subsubsection{Viewpoint Discrepancy (Table~\ref{tab:height}, Fig.~\ref{fig:walk}(d--e))}
As the headset height increases from $0.47$ to $1.62$\,m, the median error of image relocalization increases from $0.07$ to $0.86$\,m and that of object matching remains between $0.21$ and $0.34$\,m, with 90th percentiles reaching $10.3$ and $7.9$\,m at standing height.
Geometric matching registered from scratch is unreliable at every height (90th percentile above $18$\,m), as registrations slid along the corridor or rotated by $180^\circ$ still fit most of the map, and a one-time alignment drifts regardless of height ($0.27$\,m with SLAM, $3.35$\,m with odometry).
In contrast, the median error of \textbf{MotionAlign} increases only from $0.02$ to $0.05$\,m, below that of geometric tracking from a perfect initial alignment ($0.07$--$0.09$\,m) at every height, with the transformed robot depth remaining consistent with the headset's map at standing height (Fig.~\ref{fig:walk}(d)).
This insensitivity follows from the reliance on robot motion, which is independent of the observer's viewpoint.
TCAFF performs on par with \textbf{MotionAlign} here, since the simulated walks contain no second mover and the identity decision is never contested.

% \subsection{Qualitative Results}
% % Ashwin: points to cover, all tied to Fig.~\ref{fig:walk}. Replace the bullets with prose.
% \begin{itemize}
% \item Real walk (a): the robot's depth placed by \textbf{MotionAlign} falls on the headset's walls along the whole corridor, and its path follows the tag's sightings.
% \item Error over time (b): AprilTag + odometry drifts to about 0.8\,m midway through the walk and geometric matching wanders between roughly 0.2 and 0.6\,m, while \textbf{MotionAlign} stays below 0.37\,m throughout.
% \item Identity (c): with a synthetic person alongside, motion matching is undecided much of the time and TCAFF often commits to the person (137 of 267 outputs wrong), while \textbf{MotionAlign} settles on the robot within about 1\,s (median) and is never wrong (0 of 365).
% \item Simulation (d): the placed depth again lies on the walls with the headset at standing height.
% \item Headset height (e): raising the headset from 0.47 to 1.62\,m moves \textbf{MotionAlign}'s median only from 0.02 to 0.05\,m, while image relocalization degrades to 0.86\,m at standing height and object matching stays at 0.21--0.35\,m; TCAFF, with only one mover to follow in simulation, stays close to \textbf{MotionAlign}.
% \end{itemize}

\section{Conclusion}
\label{sec:conclusion}

This paper presents \textbf{MotionAlign}, which aligns an AR headset and a mobile robot by recognizing the robot from its motion, using only onboard RGB-D sensing and odometry.
Its marker-free cold start produces an accurate alignment within seconds of the robot's first motion, at $0.10$/$0.20$\,m median and 90th-percentile overlay error on a real walk, without the drift of a one-time alignment.
By relying on the robot's observed motion rather than on shared views of the scene, \textbf{MotionAlign} remains largely insensitive to the height difference between the two devices, and its filtered position correction keeps it accurate when the robot is intermittently out of view.
Its multi-hypothesis posterior identifies the robot among competing movers added to a real walk, and recovers when an occluded robot causes an incorrect commitment.

The evaluation replays one real walk with synthetic competing movers and studies the height gap in simulation.
Future work will evaluate \textbf{MotionAlign} across more environments and with real bystanders, and integrate it with motion planning for headset-based human--robot collaboration, where a target indicated through the headset must be interpreted precisely in the robot's frame.

\bibliographystyle{plainnat}
\bibliography{references}

\end{document}